\PassOptionsToPackage{table}{xcolor}
\documentclass[11pt]{article}
\usepackage[preprint]{acl}
\usepackage{times}
\usepackage{latexsym}
\usepackage[T1]{fontenc}
\usepackage[utf8]{inputenc}
\usepackage{microtype}
\usepackage{inconsolata}
\usepackage{graphicx}
\usepackage{amsmath}
\usepackage{amssymb}
\usepackage{booktabs}
\usepackage{makecell}
\usepackage{pifont}
\usepackage{placeins}
\usepackage{tcolorbox}
\tcbuselibrary{skins}

\definecolor{hingerow}{RGB}{252,236,236}
\newcommand{\cmark}{\ding{51}}
\newcommand{\xmark}{\ding{55}}
\newcommand{\gain}[1]{{\scriptstyle\,\textcolor{gray}{(#1)}}}

\title{\fontsize{17}{20}\selectfont
Hinge: Learning Efficient Long-Horizon Software\\
Agents from Compaction Boundaries\par}
\author{%
  Chenghao Sun\textsuperscript{1,4}\quad
  Yingcheng Shi\textsuperscript{2}\quad
  Yongbin Li\textsuperscript{2}\thanks{\raggedright Corresponding authors:
  \href{mailto:shuide.lyb@alibaba-inc.com}{shuide.lyb@alibaba-inc.com},
  \href{mailto:min.yang@siat.ac.cn}{min.yang@siat.ac.cn}.}\quad
  Xinmin Liu\textsuperscript{5}\\
  \bfseries Yihong Dong\textsuperscript{6}\quad
  Jibao Xie\textsuperscript{2}\quad
  Xander Xu\textsuperscript{3}\quad
  Hu Wei\textsuperscript{3}\\
  \bfseries Shiwen Ni\textsuperscript{4}\quad
  Min Yang\textsuperscript{4}\footnotemark[2]\quad
  Yu Ding\textsuperscript{2}\\[5pt]
  \normalsize\normalfont\textsuperscript{1}University of Chinese Academy of Sciences\\
  \normalsize\normalfont\textsuperscript{2}Alibaba Token Hub, Alibaba Group\quad
  \textsuperscript{3}Alibaba Group\\
  \normalsize\normalfont\textsuperscript{4}SIAT\quad
  \normalsize\normalfont\textsuperscript{5}THU\quad
  \textsuperscript{6}SJTU
}
\hypersetup{
  pdftitle={Hinge: Learning Efficient Long-Horizon Software Agents from Compaction Boundaries},
  pdfauthor={Chenghao Sun, Yingcheng Shi, Yongbin Li, Xinmin Liu, Yihong Dong, Jibao Xie, Xander Xu, Hu Wei, Shiwen Ni, Min Yang, Yu Ding}
}

\begin{document}
% The second symbolic title footnote is a dagger, shared by both contacts.
\setcounter{footnote}{1}
\maketitle

\begin{abstract}
Long-horizon software engineering agents rely on context compaction to
continue beyond a bounded context. However, sparse terminal rewards conflate
pre-compaction history with subsequent decisions, making outcome and
efficiency credit difficult to localize. Existing critic-based and
trajectory-level approaches either
estimate long-range credit indirectly or assign the same coarse signal across
decisions with different effects. We introduce Hinge, which treats compaction
boundaries as natural comparison points. By sampling alternative
continuations from a shared pre-compaction history, Hinge distinguishes credit
for the accumulated history from credit for subsequent decisions and
localizes efficiency feedback to the behavior being compared. With
Qwen3.5-9B and a 64k working context, Hinge achieves success rates of 37.66\%,
52.40\%, and 36.80\% on SWE-rebench, SWE-bench Verified, and SWE-bench
Multilingual, respectively, outperforming CompactionRL (PPO) and GRPO across
all three benchmarks. On tasks solved by both Hinge and GRPO, Hinge further uses
30.7--39.1\% fewer environment actions and 7.6--21.7\% fewer generated
tokens.
\end{abstract}

\section{Introduction}
\label{sec:introduction}

\begin{figure}[t!]
    \centering
    \includegraphics[width=\columnwidth]{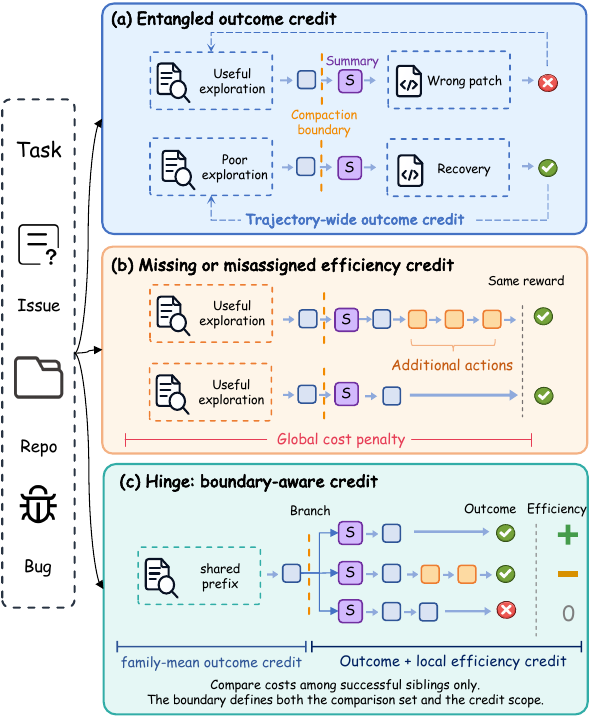}
    \caption{Credit assignment in compacted trajectories. GRPO uses
    trajectory-level outcomes, CompactionRL estimates segment credit with a
    critic and cross-trajectory correction, and Hinge compares continuations
    from a shared compaction boundary to separate history and continuation
    credit.}
    \label{fig:motivation}
\end{figure}

Language-model agents for software engineering must do more than generate
code: they navigate repositories, diagnose failures, modify implementations,
run tools, and revise their approach from the resulting feedback~\citep{yang2024sweagent}. These
interactions accumulate histories that can exceed the model's working
context. Long-horizon agents therefore rely on external memory or context
compaction to preserve task state under a bounded context
budget~\citep{packer2023memgpt,wu2025resum,lu2025supo,sun2025contextfolding}.
For software engineering agents, compaction summarizes earlier interactions
so that execution can continue beyond the original context
window~\citep{li2026compactionrl,zhang2026autocompact}.

Compaction alleviates memory pressure, but it does not resolve how sparse
terminal supervision should be assigned across a long, segmented trajectory.
Reinforcement learning (RL) for software agents often observes only whether
the final patch passes the task's tests~\citep{li2026compactionrl}. This outcome jointly reflects the
interaction history accumulated before compaction and the decisions made
afterward. A useful history can be followed by a failed continuation, while
later decisions can recover from earlier mistakes; successful continuations
can also differ substantially in execution cost. The central challenge is
therefore to distinguish credit for the shared history from credit for
subsequent decisions, while assigning efficiency feedback only to the
behavior that incurs the cost. Figure~\ref{fig:motivation} illustrates this
credit-assignment gap.

Existing approaches typically learn from terminal outcomes with PPO or
GRPO. PPO assigns preceding decisions credit through fitted value
estimates~\citep{schulman2017ppo}, so long-horizon credit depends on the
accuracy of the learned critic. CompactionRL adapts this approach to compacted
trajectories through cross-trajectory GAE, which rescales segment credit by
its distance from the final outcome~\citep{li2026compactionrl}; however, this
correction represents the long-range effects of earlier summaries indirectly
rather than evaluating the same history under alternative continuations.
GRPO avoids a learned critic by comparing complete-trajectory
outcomes~\citep{shao2024deepseekmath}, but its trajectory-level feedback
cannot separate the contribution of a shared history from that of one
particular continuation. The same coarse assignment limits efficiency
learning: correctness-only feedback does not distinguish successful
trajectories with different costs, whereas broadcasting a whole-trajectory
cost attributes later execution to earlier
exploration~\citep{yi2025shorterbetter,wang2025acting}. Neither approach directly uses
multiple continuations of the same intermediate history to localize outcome
and efficiency credit.

We introduce \textbf{Hinge}, named for the role of compaction boundaries as
hinges connecting shared histories to alternative continuations. By sampling
alternative continuations from the same pre-compaction history, Hinge obtains
evidence about both the quality of the shared history and the decisions made
afterward. It uses these comparisons to separate credit before and after
compaction and to localize efficiency feedback to the behavior being
compared. Hinge thus turns compaction from a memory-management operation into
a structure for assigning more targeted supervision during long-horizon
policy optimization.

Using Qwen3.5-9B with a 64k working context, Hinge achieves success rates of
37.66\%, 52.40\%, and 36.80\% on SWE-rebench, SWE-bench Verified, and
SWE-bench Multilingual, respectively. These results exceed CompactionRL (PPO)
by 4.54, 6.20, and 5.93 percentage points and GRPO by 0.97, 4.60, and
4.92 points. On tasks solved by both Hinge and GRPO, Hinge uses
30.7--39.1\% fewer environment actions and 7.6--21.7\% fewer generated tokens
across the three benchmarks.

\begin{figure*}[!t]
    \centering
    \includegraphics[width=\textwidth]{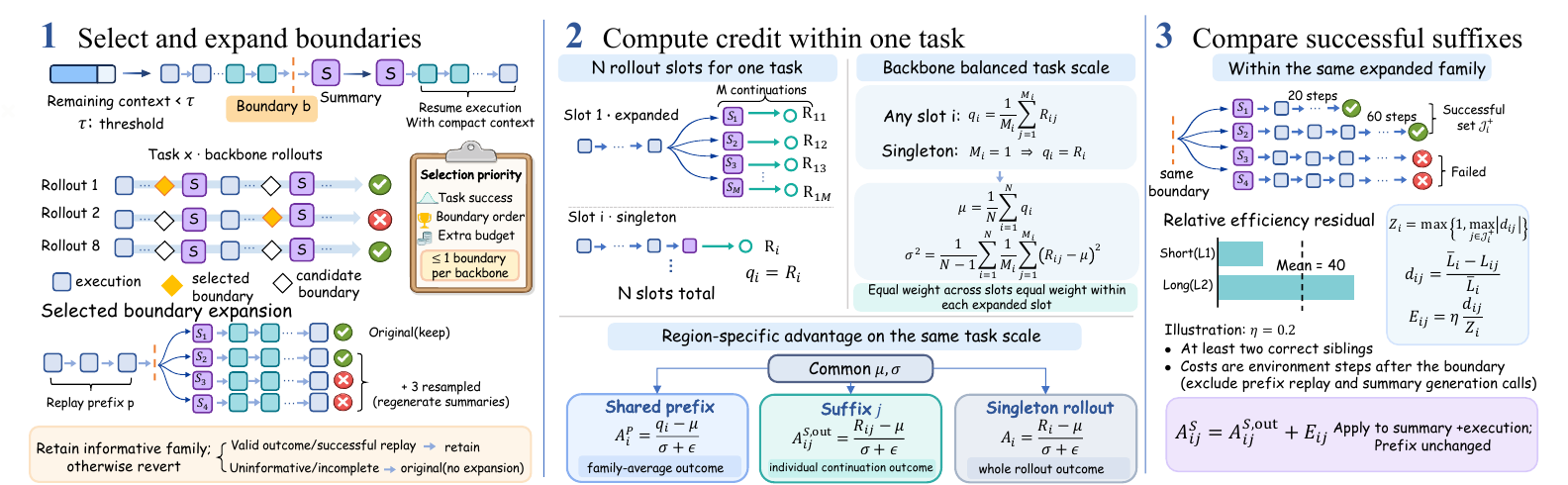}
    \caption{Overview of Hinge. Selected compaction boundaries are expanded by
    replaying the prefix and resampling summaries and continuations. Retained
    families provide aggregate prefix feedback and individual suffix feedback
    on a shared task-level scale. Relative execution costs among successful
    siblings refine suffix credit while leaving prefix supervision unchanged.
    The family mean denoted by $q_i$ in the diagram is $\overline R_i$ in the text.}
    \label{fig:hinge-pipeline}
\end{figure*}

\section{Related Work}
\label{sec:related-work}

\paragraph{Context Management for Long-Horizon Agents.}
Long-horizon agents manage growing histories through external memory or
context compaction. MemGPT moves information between memory
tiers~\citep{packer2023memgpt}, while summarization-based methods retain task
state in a compact context. ReSum trains agents over periodically summarized
trajectories~\citep{wu2025resum}, SUPO jointly optimizes summarization and tool
use~\citep{lu2025supo}, and Context-Folding learns to execute subtasks in
temporary trajectories before folding their results into the main
context~\citep{sun2025contextfolding}. For software engineering agents,
CompactionRL jointly trains task execution and summary generation, using
token-level loss normalization and cross-trajectory generalized advantage
estimation to handle segmented rollouts~\citep{li2026compactionrl}.
AutoCompact further learns task-dependent compaction timing through
judge-guided supervised fine-tuning followed by GRPO, allowing agents to
compact before reaching a fixed context threshold~\citep{zhang2026autocompact}.
SWE-MeM learns proactive, span-selective memory compression through curriculum
fine-tuning and memory-aware GRPO, combining trajectory splitting with
step-level credit masks~\citep{gao2026swemem}.
These works study how context management supports continued execution. Building
on CompactionRL, Hinge uses compaction boundaries to organize comparisons among
alternative continuations and assign their feedback to the shared history and
subsequent decisions.

\paragraph{Credit Assignment in Multi-Turn Agent Reinforcement Learning.}
Outcome-supervised policy optimization differs in how it assigns credit to
preceding decisions. Actor--critic PPO estimates advantages with a learned value
function~\citep{schulman2017ppo}, whereas outcome-supervised GRPO uses
group-relative rewards to supervise sampled responses~\citep{shao2024deepseekmath}.
For compacted rollouts, CompactionRL
introduces cross-trajectory GAE, discounting segment-local advantages according
to the number of subsequent trainable tokens to account for their distance
from the final outcome~\citep{li2026compactionrl}. Finer-grained alternatives
include hierarchical value learning in ArCHer~\citep{zhou2024archer} and
episode- and step-level grouping in GiGPO~\citep{feng2025gigpo}.
Branch-based methods obtain local comparisons by resampling continuations from
shared prefixes or restored sandbox states~\citep{zhao2026branpo,he2026bpo}.
Tree-GRPO uses tree-structured rollouts with shared prefixes and combines
intra-tree and inter-tree relative advantages for agent
training~\citep{ji2026treegrpo}.

Hinge uses continuations sampled at compaction boundaries to assign aggregate
outcome credit to shared prefixes and branch-specific credit to suffixes.
The same structure supports a suffix-local efficiency
preference among successful continuations, connecting cost-aware
feedback~\citep{yi2025shorterbetter,wang2025acting,golubev2025longcontext} to the scope of credit
assignment.

\section{Methodology}
\label{sec:methodology}

Hinge compares continuations from shared compaction boundaries to separate
prefix and suffix credit and localize efficiency feedback.
Figure~\ref{fig:hinge-pipeline} outlines the framework.

\subsection{Problem Setup and Preliminaries}
\label{sec:problem-setup}

The policy $\pi_\theta$ inspects repositories, edits code, and executes tools
within a working-context budget $W$. Following
CompactionRL~\citep{li2026compactionrl}, it summarizes earlier interactions
near this limit and resumes from the summary, task instructions, and recent
history. Full interactions remain recorded; prompts are in
Appendix~\ref{app:compaction-prompts}.

A rollout $\tau$ contains both task execution and summary generation.
Compaction divides its training representation into \emph{segments}.
Generated summary and execution tokens participate in policy optimization;
instructions, tool observations, and copied context are masked from the loss.

For a completed rollout, let $C(\tau)\in\{0,1\}$ indicate task correctness and
$F(\tau)\in\{0,1\}$ indicate normal termination. We use the terminal reward
\begin{equation}
    R(\tau)=\lambda_{\mathrm c}C(\tau)
            +\lambda_{\mathrm f}F(\tau),
    \label{eq:terminal-reward}
\end{equation}
The nonnegative coefficients weight correctness and normal termination,
which need not coincide. Values and rollout settings are in
Appendix~\ref{app:training-configuration}.

\subsection{Boundary Selection and Branching}
\label{sec:boundary-branching}

For each task, we first complete a group of original \emph{backbone} rollouts
and obtain their correctness outcomes. We allocate additional continuations
to recorded boundaries where comparisons are expected to be informative,
favoring tasks with intermediate success rates and earlier compactions.
Selection allocates branching computation among existing boundaries; it does
not change the compaction trigger.
Let $\widehat p_t$ be task $t$'s success rate among valid original backbones.
After success-rate-dependent candidate gating, the dynamic priority of
boundary $b$ from task $t$ is
\begin{equation}
    s_t(b)=u(\widehat p_t)\,w_{r(b)}\,\rho^{n_t},
    \label{eq:boundary-priority}
\end{equation}
where $u$ favors intermediate success rates, $w_{r(b)}$ decreases with
compaction order, and $\rho^{n_t}$ discounts tasks already allocated $n_t$
boundaries, with $0<\rho<1$. Selection balances original success and failure
outcomes within each task and permits at most one boundary per backbone.
Original suffix token counts estimate the cost against a soft generation
budget. Section~\ref{sec:boundary-selection-analysis} and
Appendix~\ref{app:selection-diagnostics} examine the selection signal across
success rates and boundary orders; Appendix~\ref{app:boundary-selection}
gives the gating, allocation, and retention rules.

A selected boundary splits backbone $i$ immediately before summary generation
into prefix $p_i$ and original suffix $s_{i1}$. Replaying the prefix and
resampling the summary and subsequent execution produces a family
$\tau_{ij}=p_i\oplus s_{ij}$, where $j$ indexes continuations of the same
recorded prefix. Each suffix extends to termination, including any later
compactions. Placing the split before summary generation allows the comparison
to capture both what information is retained and how it is used afterward,
while keeping the preceding interaction history fixed. Replay details are in
Appendix~\ref{app:boundary-selection}.

We retain valid mixed-success families, together with all-success families
whose suffix action counts show sufficient contrast
(Appendix~\ref{app:boundary-selection}); every other backbone reverts to its
original rollout. Let $M_i$ be the retained family size. A reverted or
unexpanded backbone selects no boundary, so no prefix--suffix split exists:
its family is a singleton, $M_i=1$, and the rollout is credited as a whole.

\subsection{Boundary-aware Credit Assignment}
\label{sec:boundary-credit}

For a task with $N$ valid backbones after retention, let $R_{ij}$ and $C_{ij}$
denote trajectory reward and correctness. Family-average reward estimates
prefix quality, and each backbone contributes equally to the task mean:
\begin{equation}
    \overline R_i=\frac{1}{M_i}\sum_{j=1}^{M_i}R_{ij},
    \qquad
    \mu=\frac{1}{N}\sum_{i=1}^{N}\overline R_i.
    \label{eq:family-score}
\end{equation}
The corresponding normalization scale includes reward variation both within
and across families. For $N>1$, it is
\begin{equation}
    \sigma^2=\frac{1}{N-1}\sum_{i=1}^{N}\frac{1}{M_i}
        \sum_{j=1}^{M_i}(R_{ij}-\mu)^2.
    \label{eq:task-scale}
\end{equation}
We set $\sigma=0$ for $N=1$. Equal family weights prevent expansion from
increasing a backbone's influence on task statistics.

The family mean evaluates a prefix across alternative futures rather than
tying it to a single continuation. Each suffix retains its own outcome,
allowing continuations of the same history to receive different credit.
With stabilizer $\epsilon_{\mathrm n}>0$ and suffix-efficiency adjustment
$E_{ij}$ defined below, prefix and suffix advantages are
\begin{equation}
    \begin{aligned}
    A_i^{\mathrm P}
       &=\frac{\overline R_i-\mu}{\sigma+\epsilon_{\mathrm n}},\\
    A_{ij}^{\mathrm S}
       &=\frac{R_{ij}-\mu}{\sigma+\epsilon_{\mathrm n}}+E_{ij}.
    \end{aligned}
    \label{eq:combined-region-advantages}
\end{equation}
Both outcome terms share a task-level scale and agree in their family means.
After retention, we zero both normalized outcome terms if no continuation is correct or
$\sigma\leq\epsilon_{\mathrm n}$, preventing termination-only credit in
all-failure groups. This does not disable $E_{ij}$.
If a task's retained continuations all succeed with identical rewards,
only efficiency credit remains. A family with one successful suffix can
provide outcome contrast, but no within-family efficiency comparison.

For efficiency credit, we compare successful suffixes that share the same
prefix. Let $L_{ij}$ count environment interaction steps from the boundary
to termination, including the final response but excluding replay, summary
generation, and evaluation. Let $\overline L_i$ be the arithmetic mean of
this count over successful siblings. When at least two siblings succeed and
$\overline L_i>0$, each successful suffix receives
\begin{equation}
    \begin{aligned}
    d_{ij}&=\frac{\overline L_i-L_{ij}}{\overline L_i},\\
    E_{ij}&=\eta\,
       \frac{d_{ij}}{\max\{1,\max_{k:C_{ik}=1}|d_{ik}|\}},
    \end{aligned}
    \label{eq:efficiency-adjustment}
\end{equation}
where $\eta\geq0$ controls the strength of the adjustment. We set $E_{ij}=0$
for unsuccessful suffixes and whenever this comparison is unavailable.
The denominator bounds adjustments by $\eta$ and preserves their zero mean
among successful siblings, rewarding shorter continuations and penalizing
longer ones.

Efficiency credit leaves prefix supervision unchanged but includes suffix
summary tokens, since summaries condition subsequent execution. These
centering properties precede the token-level safeguards in
Appendix~\ref{app:token-objective}.
Restricting the comparison to successful siblings favors concise execution
without rewarding failed continuations merely for stopping early.

\subsection{Policy Optimization with Hierarchical Weighting}
\label{sec:hierarchical-optimization}

To avoid counting shared prefixes repeatedly, each original backbone receives
equal base weight, split between its prefix $p_i$ and its suffixes $s_{ij}$
(Section~\ref{sec:boundary-branching}). The prefix's share is its fraction of
the trainable tokens in the original rollout, that is, of $p_i$ and the
recorded continuation $s_{i1}$:
\begin{equation}
    \omega_i=
    \frac{|p_i|}{|p_i|+|s_{i1}|}.
    \label{eq:prefix-loss-proportion}
\end{equation}
Here $|\cdot|$ counts a region's trainable tokens, and a backbone enters the
loss only if $|p_i|+|s_{i1}|>0$. Measuring the split against the
original suffix $s_{i1}$ rather than against the new continuations keeps
$\omega_i$ fixed as $M_i$ grows, and a singleton family has $\omega_i=1$.

We call a prefix or a suffix a \emph{region}. For a region
$v\in\{p_i\}\cup\{s_{ij}\}_{j=1}^{M_i}$, let
\begin{equation}
    \overline\ell_\theta(v)=\frac{1}{|v|}\sum_{u\in v}\ell_{\theta,u},
    \label{eq:region-mean-loss}
\end{equation}
where $|v|$ is its number of trainable tokens and token $u$ carries the
advantage of the region that contains it
(Equation~\ref{eq:combined-region-advantages}). We use a clipped policy-ratio
surrogate~\citep{schulman2017ppo} over these regional means.
The token-level surrogate, safeguards, and training--inference correction
are specified in Appendix~\ref{app:token-objective}.

Indexing original backbones across the batch by $i$, let $B$ be their nominal
total count. Advantages are computed within each backbone's own task group.
The hierarchical objective is
\begin{equation}
    \begin{aligned}
    &\mathcal L(\theta)={}\\
    &\quad\frac{1}{B}\sum_{i=1}^{B}
       \Biggl[\omega_i\overline\ell_\theta(p_i)
       +\frac{1-\omega_i}{M_i}
        \sum_{j=1}^{M_i}\overline\ell_\theta(s_{ij})\Biggr].
    \end{aligned}
    \label{eq:hierarchical-objective}
\end{equation}
The prefix is counted once and suffix weight is shared equally across
retained continuations. Regional means span all compaction segments.
Invalid backbones and regions without trainable tokens contribute zero
without redistributing their weight.
Thus, extra branches enrich credit-assignment evidence without increasing a
backbone's base weight. For an unexpanded backbone, $\omega_i=1$ and the
objective reduces to the mean token loss of its original rollout.

\section{Experiments}
\label{sec:experiments}

\subsection{Experimental Setup}
\label{sec:experimental-setup}

\paragraph{Models and training data.}
Our primary experiments start from the publicly released post-trained
Qwen3.5-9B checkpoint~\citep{qwen2026qwen35} and use 2,958 software
engineering tasks from SWE-rebench~\citep{badertdinov2025swerebench}.
We also train Qwen3.8-27B~\citep{qwen2026qwen38} on a 3,000-task mixture
drawn from ScaleSWE, SWE-rebench V2, OpenSWE, and SWE-rebench. Source references
and mixture counts are given in Appendix~\ref{app:experimental-data}.
Qwen3.8-Flash~\citep{qwen2026qwen38flash} and
DeepSeek-V4.1-Flash~\citep{deepseek2026v41flash} provide additional
uncompressed baselines.

\paragraph{Evaluation benchmarks.}
The 9B experiments use SWE-rebench~\citep{badertdinov2025swerebench}, SWE-bench
Verified~\citep{openai2024swebenchverified}, and SWE-bench
Multilingual~\citep{yang2025swesmith}. We use a fixed SWE-rebench subset of
77 tasks with no task-identifier overlap with the training corpus, the
500-task Verified set, and a fixed 298-task Multilingual subset.
The 27B comparison uses Verified, Multilingual, and a 111-task panel from
DeepSWE~\citep{datacurve2026deepswe}, which evaluates long-horizon software
engineering. Dataset details are given in Appendix~\ref{app:experimental-data}.

\paragraph{Agent scaffold and implementation.}
We use ROLL~\citep{wang2025roll} with the Qoder scaffold~\citep{qoder2026tools}
for repository inspection, editing, and tool execution. Closed-book evaluation
prohibits external source code or solution retrieval
(Appendix~\ref{app:qoder-scaffold}). Following
CompactionRL~\citep{li2026compactionrl}, the 9B comparison uses 64k compaction
with additional summary-generation capacity; the 27B comparison uses 128k
(Appendix~\ref{app:compaction-configuration}). For both model scales, GRPO
and Hinge use 16 nodes, while CompactionRL (PPO) uses 20. Training settings
are in Appendix~\ref{app:training-configuration}.

\paragraph{Comparison methods.}
The main baselines are the initial model before our RL training
(\textit{Base}), CompactionRL (PPO), and
GRPO~\citep{shao2024deepseekmath}. CompactionRL (PPO) uses a learned critic
and cross-trajectory generalized advantage estimation across compaction
segments~\citep{li2026compactionrl}; both RL baselines use binary correctness
rewards. The component study augments GRPO with normal-termination reward,
then adds full-trajectory efficiency credit on top of that reward.
Uncompressed context settings use GRPO.

\paragraph{Evaluation metrics.}
We report evaluator-determined task success rates. Table~\ref{tab:main-9b}
also reports the unweighted mean across the three primary benchmarks.
Execution cost is measured in environment actions and generated tokens.
Actions include the final response but exclude summary generation; generated
tokens include summaries but exclude prompts and tool observations. We
distinguish costs over all attempts, successful attempts, and tasks solved by
both checkpoints being compared. Peak context denotes the configured maximum
working-context window, following
CompactionRL~\citep{li2026compactionrl}; summary-generation headroom is
specified separately in Appendix~\ref{app:compaction-configuration}.
Comparison settings and cost accounting are described in
Appendices~\ref{app:baseline-configuration}
and~\ref{app:trajectory-analysis}.

\subsection{Main Results}
\label{sec:main-results}

Table~\ref{tab:main-9b} compares our Qwen3.5-9B compaction results against
uncompressed Qoder baselines under the same evaluation protocol.

\begin{table*}[!t]
    \centering
    \small
    \setlength{\tabcolsep}{2.8pt}
    \renewcommand{\arraystretch}{1.08}
    \begin{tabular}{@{}lccccccc@{}}
        \toprule
        \makecell[l]{Model /\\method} & \makecell[c]{Peak\\length}
        & \makecell[c]{Compaction\\training} & \makecell[c]{Compaction\\inference}
        & \makecell[c]{SWE-\\rebench}
        & \makecell[c]{SWE-bench\\Verified}
        & \makecell[c]{SWE-bench\\Multilingual}
        & Mean \\
        \midrule
        \rowcolor{gray!12}
        \multicolumn{8}{c}{\textit{Qoder scaffold}} \\
        \midrule
        Qwen3.8-Flash & 256k & -- & \xmark & 45.13 & 73.8 & 61.74 & 60.22 \\
        DeepSeek-V4.1-Flash & 256k & -- & \xmark & 52.92 & 78.20 & 64.43 & 65.18 \\
        Qwen3.8-27B & 256k & -- & \xmark & 44.16 & 68.60 & 61.41 & 58.06 \\
        Qwen3.5-9B & 256k & -- & \xmark & 29.87 & 48.40 & 28.52 & 35.60 \\
        \midrule
        Qwen3.5-9B & 64k & -- & \cmark & 26.30 & 43.60 & 27.85 & 32.58 \\
        \quad + GRPO & 64k & \cmark & \cmark
        & $36.69\gain{+10.39}$ & $47.80\gain{+4.20}$ & $31.88\gain{+4.03}$
        & $38.79\gain{+6.21}$ \\
        \quad + CompactionRL (PPO) & 64k & \cmark & \cmark
        & $33.12\gain{+6.82}$ & $46.20\gain{+2.60}$ & $30.87\gain{+3.02}$
        & $36.73\gain{+4.15}$ \\
        \rowcolor{hingerow}
        \quad + Hinge (ours) & 64k & \cmark & \cmark
        & $\mathbf{37.66}\gain{+11.36}$ & $\mathbf{52.40}\gain{+8.80}$ & $\mathbf{36.80}\gain{+8.95}$
        & $\mathbf{42.29}\gain{+9.70}$ \\
        \bottomrule
    \end{tabular}
    \caption{Main results. Scores are task success rates (\%, higher is better).
    Parenthesized values report absolute percentage-point changes from the
    Qwen3.5-9B 64k base model; Mean averages the three benchmarks equally.
    Bold marks the best score within this block; -- denotes unavailable or
    not-applicable entries.}
    \label{tab:main-9b}
\end{table*}

Within the controlled 64k compaction setting, Hinge achieves 52.40\% on
Verified and 36.80\% on Multilingual, exceeding GRPO by 4.60 and 4.92
percentage points, respectively. The corresponding improvements over
CompactionRL (PPO) are 6.20 and 5.93 points. The reward and credit
comparisons below examine whether these gains can be reproduced by modifying
whole-trajectory feedback alone.

\paragraph{Qwen3.8-27B with 128k compaction.}
Table~\ref{tab:main-27b} extends the comparison to Qwen3.8-27B.
Hinge achieves the highest success rate on all three benchmarks, improving
over the initial model by 3.00 percentage points on Verified, 3.35 on
Multilingual, and 5.40 on DeepSWE. It also outperforms both GRPO and
CompactionRL (PPO), extending the gains to a larger model and a longer
working context.

\begin{table}[t]
    \centering
    \footnotesize
    \setlength{\tabcolsep}{3.5pt}
    \renewcommand{\arraystretch}{1.08}
    \begin{tabular}{@{}cccc@{}}
        \toprule
        Method & Verified & Multilingual & DeepSWE \\
        \midrule
        Base & 72.60 & 58.39 & 27.03 \\
        GRPO & 72.20 & 59.73 & 28.83 \\
        CompactionRL (PPO) & 74.60 & 59.40 & 26.13 \\
        \rowcolor{hingerow}
        Hinge (ours) & \textbf{75.60} & \textbf{61.74} & \textbf{32.43} \\
        \bottomrule
    \end{tabular}
    \caption{Qwen3.8-27B results with 128k compaction. Scores are success
    rates (\%); bold marks the best per benchmark. Base is the initial model
    evaluated with the same context and compaction setting.}
    \label{tab:main-27b}
\end{table}

\subsection{Ablation Studies}
\label{sec:ablations}

\paragraph{Reward and credit configurations.}
Table~\ref{tab:credit-ablation} compares Hinge with two cumulative additions
to GRPO ($R=C$). \emph{Termination reward} uses $R=0.9C+0.1F$, where $F$
indicates normal termination. \emph{Full-trajectory efficiency} retains this
reward and adjusts advantages using total action counts of successful
rollouts for the same task. The adjustment covers all trainable tokens,
including those before compaction, without branching. Hinge uses the same
reward but compares continuations from a shared boundary and assigns
efficiency credit only to suffixes.
\begin{table}[t]
    \centering
    \footnotesize
    \setlength{\tabcolsep}{2.8pt}
    \renewcommand{\arraystretch}{1.08}
    \begin{tabular}{@{}lccc@{}}
        \toprule
        Method & Rebench & Verified & Multi. \\
        \midrule
        GRPO & 36.69 & 47.80 & 31.88 \\
        \quad + termination reward & 35.71 & 47.60 & 29.87 \\
        \quad + full-trajectory efficiency & 30.84 & 50.20 & 33.56 \\
        \rowcolor{hingerow}
        Hinge (ours) & \textbf{37.66} & \textbf{52.40} & \textbf{36.80} \\
        \bottomrule
    \end{tabular}
    \caption{Reward and credit ablations for Qwen3.5-9B with 64k compaction
   during training and inference. Indented additions are cumulative:
    full-trajectory efficiency retains termination reward and adds
    trajectory-wide efficiency credit without branching. Hinge uses
    boundary-based comparisons and suffix credit.
    Scores are success rates (\%).}
    \label{tab:credit-ablation}
\end{table}

Termination reward alone does not improve Verified or Multilingual.
Adding full-trajectory efficiency raises these scores to 50.20\% and
33.56\%; Hinge gains another 2.20 and 3.24 points. This supports the combined
branching and localized-credit design, rather than isolating either change.
On SWE-rebench, full-trajectory efficiency lowers success from 35.71\% to
30.84\% despite suppressing action growth
(Appendix~\ref{app:action-reward-ablation}). Reducing actions alone therefore
does not ensure stronger task performance.
Settings and action-growth curves are in
Appendices~\ref{app:baseline-configuration} and~\ref{app:action-reward-ablation}.

\paragraph{Context length without compaction.}
Table~\ref{tab:context-ablation} compares 64k, 128k, and 256k uncompressed
windows before and after GRPO training, separating context length from
compaction and Hinge's credit mechanisms.

\begin{table}[t]
    \centering
    \small
    \setlength{\tabcolsep}{5pt}
    \renewcommand{\arraystretch}{1.08}
    \begin{tabular*}{\columnwidth}{@{\extracolsep{\fill}}cccc@{}}
        \toprule
        Context & Rebench & Verified & Multilingual \\
        \midrule
        \rowcolor{gray!12}
        \multicolumn{4}{c}{\textit{Before training}} \\
        \addlinespace[1pt]
        64k & 17.86 & 22.80 & 14.77 \\
        128k & 27.27 & 42.80 & \textbf{28.52} \\
        256k & \textbf{29.87} & \textbf{48.40} & \textbf{28.52} \\
        \midrule
        \rowcolor{gray!12}
        \multicolumn{4}{c}{\textit{After training}} \\
        \addlinespace[1pt]
        64k & 28.90 & 49.00 & 27.18 \\
        128k & 32.47 & 51.60 & 32.21 \\
        256k & \textbf{38.64} & \textbf{57.60} & \textbf{36.91} \\
        \bottomrule
    \end{tabular*}
    \caption{Context-length comparison for Qwen3.5-9B without compaction during
    training or evaluation. After-training results use GRPO.
    Scores are success rates (\%); bold marks the best score within each block.}
    \label{tab:context-ablation}
\end{table}

Longer uncompressed contexts also improve performance: the trained mean
increases from 35.03\% at 64k to 38.76\% at 128k and 44.38\% at 256k.
Hinge's 64k configuration exceeds the 128k uncompressed scores on Verified
and Multilingual, while 256k uncompressed GRPO remains higher on both.
The trade-off is therefore between working-context requirements and task
success, rather than an across-the-board advantage over longer contexts.
Generated-token costs are reported in
Appendix~\ref{app:trajectory-analysis}.

\subsection{Analysis}
\label{sec:analysis}

\subsubsection{Trajectory Conciseness}
\label{sec:trajectory-analysis}

\paragraph{Successful execution and matched tasks.}
All-attempt averages mix successful and failed executions, whose costs may
change as the policy solves different tasks. We therefore separate overall
action growth from execution cost on a fixed set of successful tasks.
To control task composition, we compare tasks solved both before and after
training, averaging successful repeats within each task before averaging
across tasks. Hinge reduces actions by 22.7\%, 2.8\%, and 9.0\% across the
three benchmarks, whereas GRPO increases them by 35.5\%, 71.0\%, and
23.1\% (Table~\ref{tab:matched-conciseness}). Thus, Hinge's shorter execution
persists when the comparison set holds task success fixed.

\begin{table*}[!t]
    \centering
    \small
    \setlength{\tabcolsep}{10pt}
    \renewcommand{\arraystretch}{1.08}
    \begin{tabular}{cccc}
        \toprule
        & \multicolumn{3}{c}{Mean environment actions (before $\rightarrow$ after training)} \\
        \cmidrule(lr){2-4}
        Method / setting & SWE-rebench
        & \makecell[c]{SWE-bench\\Verified} & \makecell[c]{SWE-bench\\Multilingual} \\
        \midrule
        \rowcolor{gray!12}
        \multicolumn{4}{c}{\textit{64k context with compaction}} \\
        CompactionRL (PPO) & $56.4\to49.1$ & $65.8\to61.8$ & $80.3\to69.0$ \\
        GRPO & $57.7\to78.1$ & $64.9\to111.1$ & $73.6\to90.6$ \\
        \rowcolor{hingerow}
        Hinge & $62.7\to48.5$ & $71.2\to69.2$ & $71.2\to64.9$ \\
        \midrule
        \rowcolor{gray!12}
        \multicolumn{4}{c}{\textit{GRPO without compaction}} \\
        64k context & $38.3\to53.5$ & $45.5\to60.6$ & $46.1\to68.1$ \\
        128k context & $46.3\to79.3$ & $55.1\to97.8$ & $59.3\to107.7$ \\
        256k context & $51.0\to77.9$ & $55.5\to91.5$ & $68.1\to94.3$ \\
        \bottomrule
    \end{tabular}
    \caption{Mean environment actions before $\rightarrow$ after training on
    tasks solved at both checkpoints. Successful repeats are averaged within
    task. Each row uses its own paired task set, so absolute values should not
    be compared across rows.}
    \label{tab:matched-conciseness}
\end{table*}

On tasks solved by both trained Hinge and GRPO, Hinge uses 39.1\%, 37.0\%, and
30.7\% fewer actions and 16.0\%, 21.7\%, and 7.6\% fewer tokens.
PPO also shortens successful execution; Hinge outperforms PPO in success rate,
but not uniformly in execution cost (Appendix~\ref{app:trajectory-analysis}).
These paired comparisons characterize efficiency on shared successful tasks,
not the cost of solving the entire benchmark.

\begin{figure}[t]
    \centering
    \includegraphics[width=\columnwidth]{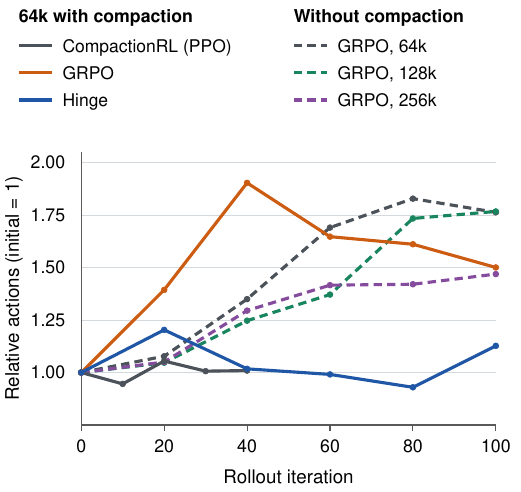}
    \caption{Normalized evaluation actions during training (step 0 = 1),
    averaged equally across three benchmarks. Solid curves use 64k
    compaction; dashed curves use uncompressed GRPO. Hinge and CompactionRL
    remain near their initial action counts, while GRPO grows in both settings.}
    \label{fig:action-dynamics}
\end{figure}

\paragraph{Action growth during training.}
Figure~\ref{fig:action-dynamics} averages evaluation actions equally across
benchmarks and normalizes by each run's initial value. For the evaluated
64k-compaction models, GRPO's actions increase by 44.3\%, 58.6\%, and
45.7\% on SWE-rebench, Verified, and Multilingual, versus $-7.8$\%,
$+3.4$\%, and $-0.5$\% for Hinge. Hinge therefore improves success without
GRPO's trajectory growth. PPO also stays near its initial action count,
so growth is not universal to RL.
The curves connect unsmoothed validation checkpoints. Iterations are indexed
within each run, so the horizontal axis describes training progression
rather than equal training computation across methods.

\paragraph{Is trajectory growth specific to compaction?}
Uncompressed GRPO also grows longer (dashed curves). For the evaluated
64k, 128k, and 256k models, mean actions increase by 69.4\%, 76.7\%, and
46.9\%. On tasks solved before and after training, increases remain
33.2--81.5\% across the nine window--benchmark combinations in
Table~\ref{tab:matched-conciseness}. Trajectory growth is therefore not
specific to compaction; boundaries instead provide comparison points for
more targeted credit assignment.

% Action counts measure execution length, not the necessity of individual
% actions. A behavior-level redundancy analysis should additionally identify
% repeated searches or unchanged verifications that produce no new evidence.
% \textit{To be completed: annotated action-level case studies of repeated
% search and verification.}

\subsubsection{Boundary Selection Analysis}
\label{sec:boundary-selection-analysis}

We examine the selector's success-rate preference
(Section~\ref{sec:boundary-branching}) using a frozen, pre-RL Qwen3.5-9B
policy on 183 tasks and 920 boundaries. Four
summaries per boundary and four continuations per summary yield 14,720
evaluations. Task success counts come from eight separate fresh rollouts.
We select summaries using two continuations and evaluate on the other two.
\emph{Held-out selection gain} measures the success-rate improvement over
uniform random summary selection, averaged over all six splits
(Appendix~\ref{app:selection-diagnostics}).
Using held-out continuations separates reusable summary quality from a
favorable outcome in the selection sample. The study measures available
comparison signal under a fixed policy, not the training effect of each
selection heuristic.

\begin{figure}[t]
    \centering
    \includegraphics[width=\columnwidth]{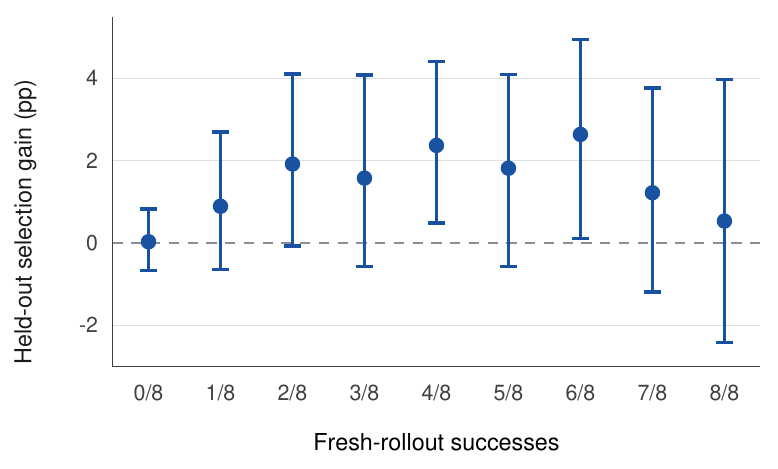}
    \caption{Held-out summary-selection gain by task correctness among eight
    fresh rollouts. Points average boundaries equally; bars show 95\%
    task-cluster bootstrap intervals.}
    \label{fig:boundary-analysis}
\end{figure}

\paragraph{Task success regime.}
Figure~\ref{fig:boundary-analysis} shows larger gains in intermediate
success-count groups. The largest point estimates occur at four and six
successes out of eight, with gains of 2.37 and 2.64 percentage points,
compared with 0.03 and 0.54 points at zero and eight successes.
Thus, additional continuations reveal more useful summary-selection
information in the intermediate regime of this panel. This pattern motivates
the intermediate-success preference of $u(\widehat p_t)$ in
Equation~\eqref{eq:boundary-priority}.

Mean selection gain also decreases from 1.99 points at the first boundary to
1.18 and 0.98 at the second and third
(Appendix~\ref{app:selection-diagnostics}), supporting the preference for
earlier boundaries without excluding later opportunities.

\section{Conclusion}
\label{sec:conclusion}

We introduced Hinge, a framework for training long-horizon software
engineering agents with context compaction. Its central idea is to use
compaction boundaries as comparison points for assigning outcome and
efficiency credit, turning context management into a source of targeted
training supervision. Comparing alternative futures of the same interaction
history separates feedback on the shared history from feedback on subsequent
decisions. Experiments on Qwen3.5-9B and Qwen3.8-27B show higher
task success than GRPO and CompactionRL across the evaluated benchmarks
under matched context settings.
The 9B cost analysis also shows fewer actions and generated tokens than GRPO
on tasks solved by both methods. The ablations show that reducing action
counts alone does not ensure stronger task performance: full-trajectory
efficiency feedback curbs action growth but does not match Hinge's success
rates. These comparisons support considering both the comparison set and
the scope of efficiency credit when jointly optimizing task success and
execution cost. These findings support learning from compaction boundaries
to improve task success while promoting concise execution.

% The preprint lets Limitations follow naturally, without review-page forcing.
\section*{Limitations}

Our evidence covers Qwen3.5-9B and Qwen3.8-27B with the Qoder scaffold and four
software engineering benchmarks, so the gains may not transfer unchanged to
other model scales, agent scaffolds, tool interfaces, or domains. Benchmark tests do not
guarantee the semantic correctness, security, or maintainability of generated
patches. Hinge also spends additional rollout computation to generate branched
suffixes; the current experiments are not compute-normalized and therefore do
not isolate the benefit of boundary-aware credit from the value of additional
generation. Moreover, action and token counts are only proxies for execution
conciseness, while matched-task comparisons condition on tasks solved by both
methods. Finally, the boundary study uses a frozen pre-RL policy and does not
measure the causal contribution of each selection heuristic during training.
Broader model and scaffold evaluations, compute-controlled training ablations,
and action-level behavioral analysis are needed to establish these boundaries
more precisely.

\bibliography{references}
\appendix
% Allow the closing wide tables to share a page with their explanatory text.
\setcounter{dbltopnumber}{3}
\renewcommand{\dbltopfraction}{0.9}
\renewcommand{\dblfloatpagefraction}{0.95}
\renewcommand{\textfraction}{0.05}
\makeatletter
\setlength{\@fptop}{0pt}
\setlength{\@fpsep}{16pt}
\setlength{\@fpbot}{0pt plus 1fil}
\setlength{\@dblfptop}{0pt}
\setlength{\@dblfpsep}{16pt}
\setlength{\@dblfpbot}{0pt plus 1fil}
\makeatother
\section{Implementation Details}
\label{app:implementation}

\subsection{Hardware and Optimization}
\label{app:training-configuration}

For both Qwen3.5-9B and Qwen3.8-27B, GRPO and Hinge use 16 training nodes,
while CompactionRL (PPO) uses 20. Context limits and compaction parameters are reported
separately in Appendix~\ref{app:compaction-configuration}.

For Qwen3.5-9B, the actor learning rate is $1.5\times10^{-6}$, the random
seed is 42, and gradients accumulate over 160 segment microbatches.
Training rows follow natural compaction segments, so one rollout batch can
produce multiple optimizer updates. Training and evaluation use temperature
1 and top-$p$ 1; top-$k$ truncation is disabled during training and set to
100 during evaluation.

For this 9B configuration, Hinge uses 16 tasks per rollout batch and eight original
backbones per task. Each expanded family contains the original suffix and
three new continuations. The reward coefficients are
$\lambda_{\mathrm c}=0.9$ and $\lambda_{\mathrm f}=0.1$, with
suffix-efficiency coefficient $\eta=0.2$. The token-level safeguards use
$A_{\max}=2$, $\delta_{\mathrm{fmt}}=0.1$, and $\kappa_{\max}=1.2$;
their definitions are given in Appendix~\ref{app:token-objective}.
No KL penalty or entropy bonus is used. Boundary allocation and its soft
generation budget are specified in Appendix~\ref{app:boundary-selection}.

\subsection{Compaction Configuration}
\label{app:compaction-configuration}
\label{app:27b-compaction}

Table~\ref{tab:compaction-configuration} compares the 64k and 128k settings
used for Qwen3.5-9B and Qwen3.8-27B. Within each compacted comparison,
GRPO, CompactionRL (PPO), and Hinge share the context and compaction settings;
Base is evaluated under the same setting without RL training.

\begin{table}[tb]
    \centering
    \footnotesize
    \setlength{\tabcolsep}{3pt}
    \renewcommand{\arraystretch}{1.08}
    \begin{tabular}{@{}lrr@{}}
        \toprule
        Parameter & 9B (64k) & 27B (128k) \\
        \midrule
        Working-context budget & 65,536 & 131,072 \\
        Compaction threshold & 55,296 & 114,688 \\
        Compaction reserve & 10,240 & 16,384 \\
        Maximum summary length & 10,240 & 16,384 \\
        Maximum sequence length & 81,920 & 163,840 \\
        Maximum compactions & 3 & 3 \\
        Retained interaction turns & 2 & Up to 2 \\
        \bottomrule
    \end{tabular}
    \caption{Compaction settings for both model scales. Lengths are in
    tokens; generation limits remain subject to available capacity.}
    \label{tab:compaction-configuration}
    \label{tab:27b-compaction}
\end{table}

Before execution generation, compaction is triggered when the current
segment exceeds the working-context budget minus its compaction reserve.
Execution then resumes from the system prompt, a summary-continuation
message, and recent interaction turns; summary tokens participate in training.
The maximum sequence length provides additional capacity for summary
generation and applies to an individual sequence, not cumulative task length.

For the 128k setting, regular generation is capped at 32,768 tokens and
the retained history is reduced from two complete assistant--observation
turns to one or zero when needed to fit the context. Summary and execution
outputs are further limited by the remaining sequence and context capacity.
A trajectory permits three compactions; crossing the threshold again ends
the rollout. The prompt interface is detailed in
Appendix~\ref{app:compaction-prompts}.

\subsection{Token-level Safeguards and Policy Surrogate}
\label{app:token-objective}

Let $A_u$ be the prefix or suffix advantage assigned to token $u$ before
postprocessing, and let $m_u$ indicate whether that token belongs to a
malformed tool-call turn. With penalty magnitude $\delta_{\mathrm{fmt}}>0$,
we first apply
\begin{equation}
    A'_u=
    \begin{cases}
    \min\{A_u-\delta_{\mathrm{fmt}},-\delta_{\mathrm{fmt}}\},&m_u=1,\\
    A_u,&m_u=0.
    \end{cases}
    \label{eq:format-penalty}
\end{equation}
The actor advantage is then
\begin{equation}
    \widehat A_u=
    \operatorname{clip}(A'_u,-A_{\max},A_{\max}),
    \label{eq:advantage-clipping}
\end{equation}
where $A_{\max}>0$. Both operations occur after the outcome advantage and
suffix-efficiency adjustment have been combined. The family-mean identities
in Section~\ref{sec:boundary-credit} concern the advantages before these
token-level transformations. These safeguards introduce no additional
whitening; a task with zero outcome credit may still receive a format penalty.

Each token $u$ has a target $y_u$ and its recorded model-visible context $c_u$.
For optimization, $\pi_{\mathrm{old}}$ denotes the policy probabilities
recomputed by the training backend before the actor update, whereas
$\pi_{\mathrm{beh},u}$ denotes the generating policy and inference backend
recorded for token $u$. We distinguish these probabilities to account for
training--inference discrepancies and generation-policy versions. Define the
policy ratio and detached importance correction as
\begin{equation}
    r_u(\theta)
       =\frac{\pi_\theta(y_u\mid c_u)}
              {\pi_{\mathrm{old}}(y_u\mid c_u)}.
    \label{eq:policy-ratio}
\end{equation}
\begin{equation}
    \begin{aligned}
    &\kappa_u={}\\
    &\quad\operatorname{sg}\!\left[
          \min\left\{
          \frac{\pi_{\mathrm{old}}(y_u\mid c_u)}
               {\pi_{\mathrm{beh},u}(y_u\mid c_u)},
          \kappa_{\max}\right\}\right],
    \end{aligned}
    \label{eq:importance-correction}
\end{equation}
where $\operatorname{sg}$ stops gradients and $\kappa_{\max}$ caps the correction.

For a policy ratio $r$ and scalar advantage $a$, define the clipped surrogate
\begin{equation}
    \begin{aligned}
    &\psi_{\mathrm{clip}}(r,a)={}\\
    &\quad\min\bigl\{ra,\operatorname{clip}(r,1-\epsilon_{\mathrm p},
                               1+\epsilon_{\mathrm p})a\bigr\},
    \end{aligned}
    \label{eq:clipped-surrogate}
\end{equation}
where $\epsilon_{\mathrm p}>0$ is the policy-ratio clipping range, distinct from
the numerical stabilizer $\epsilon_{\mathrm n}$. We use the dual-clipped
surrogate~\citep{ye2020dualclip}:
\begin{equation}
    \begin{aligned}
    &\psi(r,a)={}\\
    &\quad
    \begin{cases}
    \max\{\psi_{\mathrm{clip}}(r,a),c_{\mathrm d}a\},&a<0,\\
    \psi_{\mathrm{clip}}(r,a),&a\geq0,
    \end{cases}
    \end{aligned}
    \label{eq:dual-clipped-surrogate}
\end{equation}
with $c_{\mathrm d}=1+2\epsilon_{\mathrm p}$. The detached importance correction
in Equation~\eqref{eq:importance-correction} multiplies this surrogate after
dual clipping, giving the token loss averaged within each region in
Section~\ref{sec:hierarchical-optimization}:
\begin{equation}
    \ell_{\theta,u}
       =-\kappa_u\,\psi\bigl(r_u(\theta),\widehat A_u\bigr).
    \label{eq:token-policy-loss}
\end{equation}
No KL penalty or entropy bonus is added to this objective. Numerical values
are deferred to Appendix~\ref{app:training-configuration}. The hierarchical
weights control loss allocation rather than the number of optimizer updates,
which can change when branching increases the number of training segments.

\subsection{Compaction and Continuation Interface}
\label{app:compaction-prompts}

Compaction is implemented through a summary request followed by a continuation
message. The summary request is appended to the current interaction history,
and the policy returns a structured handoff without invoking tools. The
environment then rebuilds the context from the original system message, the
continuation message containing the generated summary, and the retained recent
interaction turns. Execution resumes with the same policy and scaffold tools;
no separate summarization model is introduced.

The exact user messages used at the two stages are reproduced below.
% Requires \usepackage{tcolorbox} in the main document's preamble.
% Keep the box definition with the prompts so their style travels with this file.
\newtcolorbox{hingePromptBox}[1]{
  colback=gray!5,
  colframe=black!70,
  coltitle=white,
  title={#1},
  fonttitle=\bfseries\small,
  fontupper=\footnotesize\ttfamily,
  left=3pt, right=3pt, top=3pt, bottom=3pt,
  boxrule=0.8pt,
  sharp corners
}
\begin{figure*}[tp]
\begin{hingePromptBox}{Compaction Prompt: Structured Handoff Summary}
The context window is almost full. Before the conversation is compacted, you
must write a comprehensive handoff summary of everything that has happened so
far, so that another agent can seamlessly continue the task from your summary
alone, without access to any of the earlier messages.

\medskip
\textbf{Do NOT call any tools in this response.} Reply with plain text only, organized
into exactly the following six sections:

\medskip
\textbf{1. Original Goal}\par
Restate the complete original task, including the repository / working
directory and the exact problem to be solved. No requirement from the original
instruction may be lost.

\medskip
\textbf{2. Completed Actions}\par
List the tool calls already performed (files read / edited / created / deleted
with their exact paths, searches run, commands executed) and the outcome of
each. Be specific enough that no completed work will be repeated.

\medskip
\textbf{3. Important Observations}\par
Record the key facts discovered so far, including relevant file paths and code
locations, exact error messages, and failed tool calls or commands together
with why they failed.

\medskip
\textbf{4. Unresolved Errors}\par
List any errors, test failures, or blockers that are still unresolved, with
their exact messages or symptoms.

\medskip
\textbf{5. Current State}\par
Describe the present state of the workspace and terminal: which files are in
what condition, what has been verified to work, and what the last actions left
behind.

\medskip
\textbf{6. Plausible Next Steps}\par
Give a concrete, ordered plan of the next actions needed to finish the task,
based on the current state.

\medskip
Be precise and factual. Quote exact file paths, command lines, and error
messages verbatim whenever they matter. The summary must be fully
self-contained: assume the reader has NOT seen any of the previous messages.
\end{hingePromptBox}

\vspace{0.2cm}
\begin{hingePromptBox}{Continuation Prompt: Resume from Compacted Context}
You are resuming a task that is already in progress. The earlier conversation
was compacted to fit the context window. Below is a handoff summary of all
prior work; it contains the original goal, the actions already completed,
important observations, unresolved errors, the current state, and plausible
next steps.

\medskip
\textless summary\textgreater\par
\{summary\}\par
\textless /summary\textgreater

\medskip
If any recent interaction turns appear after this message, they are preserved
verbatim from the previous session and reflect the latest workspace state.

\medskip
Continue the task directly from where it left off:

\smallskip
- The original goal stated in the summary is still your objective; none of its
requirements have changed.\par
- Do NOT repeat work that the summary marks as completed, and do NOT start the
task over.\par
- Keep using the same tools and follow the same rules as before to finish the
task.
\end{hingePromptBox}
\end{figure*}

\section{Boundary Selection and Analysis}
\label{app:selection-ablations}

\subsection{Selection and Family Retention}
\label{app:boundary-selection}

The selector in Section~\ref{sec:boundary-branching} allocates branching
to existing compaction boundaries after the original rollouts have finished;
it does not determine when compaction is triggered. The settings below
describe the 9B configuration. Each batch contains 16 task groups with eight
original backbones per group. Candidate boundaries come from valid original
backbones at compaction orders $r\in\{1,2,3\}$ and require a positive
estimated suffix-generation cost.

\paragraph{Task utility and candidate gating.}
For task $t$, let $N_t$ be the number of valid original backbones and
$k_t$ their number of correct outcomes, before any new continuations are
generated. We use $\widehat p_t=k_t/N_t$, excluding termination feedback
from this statistic. The task utility in
Equation~\eqref{eq:boundary-priority} is
\begin{equation}
    \begin{aligned}
    &u(p)={}\\
    &\quad
    \begin{cases}
    \exp\!\left[-\dfrac{(p-1/2)^2}{2h^2}\right],&0<p<1,\\
    0,&p\in\{0,1\},
    \end{cases}
    \end{aligned}
    \label{eq:selection-utility}
\end{equation}
with $h=1/4$. Groups with no valid backbone cannot supply candidates;
a single valid backbone necessarily has an extreme success rate.
This utility concentrates branching on tasks for which the original
rollouts already reveal outcome variation.

Before priority ranking, each boundary passes a reproducible Bernoulli
gate. Its probability is indexed by the projected success count
$j_t=\operatorname{round}(8\widehat p_t)$, clipped to $[0,8]$:
\[
    (g_0,\ldots,g_8)=(0,.1,.4,.8,1,.8,.4,.1,0).
\]
Rounding uses ties-to-even. A uniform variate derived from a stable hash of
the boundary identifier with seed zero determines whether the boundary
passes. The gate acts separately on each boundary; its probability is not
multiplied into the subsequent priority. The Gaussian utility uses the
unrounded success rate, including when fewer than eight backbones are valid.

\paragraph{Dynamic allocation.}
Boundary-order weights are $(w_1,w_2,w_3)=(1,0.6,0.4)$ and the task-repeat
discount is $\rho=0.6$. At each selection round, every task proposes its
highest-priority remaining candidate. If its previously selected backbones
have only one correctness outcome, candidates with the opposite outcome
are preferred whenever available. Proposals are then compared using
Equation~\eqref{eq:boundary-priority}, with ties broken by boundary
identifier. Selecting a boundary increments $n_t$ and removes all other
candidates on that backbone from consideration. This gives at most one
selected boundary per backbone without imposing a fixed per-task quota.

Each selected boundary generates three new suffixes. If $T_b^{\mathrm S}$
is the original suffix's generated-token count and $T_i$ is the count for
an original backbone in the batch, the cost estimate and batch budget are
\begin{equation}
    \widehat c_b=3T_b^{\mathrm S},\qquad
    \mathcal B_{\mathrm{gen}}=0.5\sum_i T_i.
    \label{eq:selection-budget}
\end{equation}
Counts include generated summaries and execution outputs, but not prompts,
tool observations, or duplicated training segments. Suffix length affects
budget accounting, not priority. Selection proceeds while cumulative
estimated cost is below the budget and candidates remain; the last complete
family may cross the budget. Actual generation can differ from the estimate,
and later family rejection does not refund the allocation.

\paragraph{Post-generation retention.}
The original suffix and three new suffixes form a four-member family.
Retention requires a complete, valid family with consistent prefix identity,
usable training tokens, and valid outcome and action-count metadata. Action
replay restores the recorded prefix; observation mismatches are recorded
rather than required to be absent. Mixed-success families are retained,
while all-failure families revert to the original backbone. An all-success
family is retained only when its suffix action counts have positive mean
$\overline L_i$ and sufficient relative range:
\begin{equation}
    D_i=\frac{\max_j L_{ij}-\min_j L_{ij}}{\overline L_i}
       \geq 0.2.
    \label{eq:family-retention-range}
\end{equation}
Here $L_{ij}$ has the environment-action definition in
Section~\ref{sec:boundary-credit}. Otherwise, the complete original backbone
is restored. An all-success family can arise within a task whose original
backbones have mixed outcomes, so this retention rule is distinct from
excluding all-success task groups before branching.

\subsection{Selection-Signal Analysis}
\label{app:selection-diagnostics}

We examine the rationale for the success-rate utility and boundary-order
weights using a frozen-policy study. Unlike training-time selection, this
study includes extreme-success task groups and all three boundary orders,
allowing their available selection signal to be compared.

\paragraph{Panel construction.}
The study uses the initial Qwen3.5-9B policy for both summary generation
and task execution, with no policy updates. We first sample eight fresh
rollouts for each of 300 candidate tasks. Tasks are eligible when at least
six rollouts contain a usable compaction. Sampling approximately equally
across correctness counts from zero to eight yields 183 tasks.
These labels use binary task correctness, independently of termination
or shaped rewards.

For each task and compaction order, we select up to two eligible source
rollouts using seeded random ordering, without conditioning on their
individual outcomes or summary contents. Selection is independent across
orders. The first-, second-, and third-boundary panels contain 366, 320,
and 234 boundaries from 183, 171, and 144 tasks, respectively.
The sampling seed is 20260809. The policy uses a 65,536-token working
context, temperature 1, top-$p$ 1, top-$k$ 100, and at most three
compactions.

At each selected boundary, we generate four summaries from the recorded
context. Prefix edits reconstruct the repository state, and each summary
is injected into the resumed context for four independently seeded
continuations. Earlier summaries remain fixed, while later compactions
occur naturally during execution. This produces a complete panel of
920 boundaries, 3,680 summaries, and 14,720 evaluated continuations.
All measurements use final binary correctness. This nested design repeats
execution under a fixed summary to study its outcome signal; Hinge training
instead jointly resamples the summary and execution in each new suffix.

\paragraph{Held-out summary selection.}
For each boundary, we enumerate the six ways to use two of the four
continuation indices for selection and reserve the other two for evaluation.
We select summaries with the highest mean correctness on the selection
split. Ties are averaged uniformly over the tied summaries. On the held-out
split, the selected summary's correctness is compared with the mean over
all four summaries, corresponding to uniform random summary selection.
We average this difference across splits and then across boundaries within
each reported group. Confidence intervals resample entire tasks with all
their boundaries, using 4,000 bootstrap replicates. Figure~\ref{fig:boundary-analysis}
reports pointwise percentile intervals. The pooled held-out gain is
1.45 percentage points, with a 95\% interval of $[0.76,2.15]$ points.
The metric measures reproducible summary-selection information under a
frozen policy, rather than improvement from an optimizer update.

\begin{figure}[t]
    \centering
    \includegraphics[width=\columnwidth]{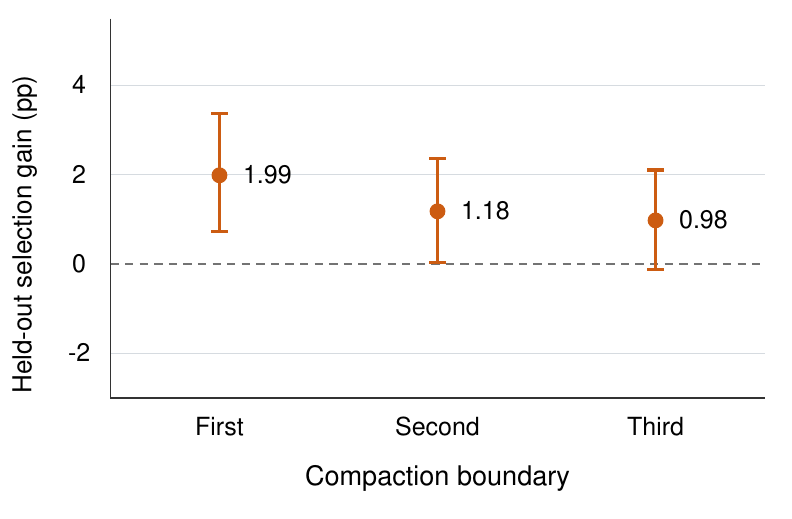}
    \caption{Held-out summary-selection gain by compaction-boundary order.
    Points average boundaries equally; bars show 95\% task-cluster bootstrap
    intervals. The point estimates decline across orders, but the intervals
    overlap.}
    \label{fig:boundary-order-analysis}
\end{figure}

\paragraph{Variation across compaction order.}
Figure~\ref{fig:boundary-order-analysis} reports the complementary breakdown
by boundary order. The point estimate decreases from 1.99 points at the first
boundary to 1.18 and 0.98 points at the second and third boundaries. The
95\% intervals for the first two estimates remain above zero, whereas the
third includes zero. Because the intervals overlap, this analysis does not
establish a pairwise difference between boundary orders; it instead indicates
that the recoverable selection signal is most consistently visible at earlier
boundaries in this frozen-policy panel. Together with the intermediate-success
gains in Section~\ref{sec:boundary-selection-analysis}, this supports the
selector's preference for intermediate-success tasks and earlier boundaries.
These diagnostics motivate the allocation rule; they do not isolate the
training effect of its gate, weights, or task-repeat discount.

\section{Experimental Details}
\label{app:experimental-details}

\subsection{Training Data and Evaluation Sets}
\label{app:experimental-data}

The 9B training corpus contains 2,958 unique SWE-rebench
tasks~\citep{badertdinov2025swerebench}. The 27B experiments use a separate
mixture of 3,000 unique tasks: 1,180 from ScaleSWE~\citep{zhao2026scaleswe},
877 from SWE-rebench V2~\citep{badertdinov2026swerebenchv2}, 665 from
OpenSWE~\citep{fu2026davincienv}, and 278 from SWE-rebench. GRPO,
CompactionRL (PPO), and Hinge use this same fixed training set. These counts
describe the training subsets used here, rather than the complete source
collections.

The fixed SWE-rebench evaluation set contains 77 Python tasks from 47
repositories and has no task-identifier overlap with either training corpus.
Its evaluation input
contains four records for each task, corresponding to repeated rollouts over
the same task set rather than 308 distinct tasks. SWE-bench Verified uses its
500-task evaluation set, and the Multilingual panel contains 298 tasks.
The 27B experiments additionally use a fixed 111-task evaluation panel from
DeepSWE~\citep{datacurve2026deepswe}. Every method is evaluated on the same
task list for each benchmark within its model comparison.

Table~\ref{tab:rebench-task-sources} lists the complete SWE-rebench evaluation
subset by repository and instance-number suffix. Together, these identify
all 77 tasks used in our experiments; the training--evaluation separation
above is defined at the task level.
% Source: appendix_materials_rebench77_and_prompts.md, task list.
\begin{table*}[!tp]
    \centering
    \footnotesize
    \setlength{\tabcolsep}{5pt}
    \renewcommand{\arraystretch}{1.04}
    \begin{tabular}{@{}p{0.60\textwidth}p{\dimexpr0.40\textwidth-10pt\relax}@{}}
        \toprule
        Repository & Instance-number suffixes \\
        \midrule
        \texttt{ASPP/pelita} & 863 \\
        \texttt{All-Hands-AI/openhands-aci} & 55 \\
        \texttt{AzureAD/microsoft-authentication-library-for-python} & 795 \\
        \texttt{CrossGL/crosstl} & 257 \\
        \texttt{DARMA-tasking/LB-analysis-framework} & 585 \\
        \texttt{Davidyz/VectorCode} & 27 \\
        \texttt{GoogleCloudPlatform/cloud-sql-python-connector} & 1221 \\
        \texttt{PennLINC/CuBIDS} & 438 \\
        \texttt{PrefectHQ/prefect} & 17123 \\
        \texttt{Toloka/crowd-kit} & 128 \\
        \texttt{allenai/rslearn} & 142 \\
        \texttt{astropy/astropy} & 17800 \\
        \texttt{boxed/mutmut} & 363 \\
        \texttt{canonical/charmcraft} & 2084 \\
        \texttt{dag-hammarskjold-library/dlx} & 512, 534 \\
        \texttt{discos/srt-single-dish-tools} & 268 \\
        \texttt{duo-labs/py\_webauthn} & 241 \\
        \texttt{ej2/python-quickbooks} & 381 \\
        \texttt{ethereum/web3.py} & 3584, 3594, 3604 \\
        \texttt{geopython/pygeoapi} & 1923 \\
        \texttt{getsentry/sentry-python} & 4179, 4231 \\
        \texttt{googleapis/python-pubsub} & 1318 \\
        \texttt{iluvcapra/pycmx} & 12 \\
        \texttt{instructlab/sdg} & 461, 484 \\
        \texttt{intel/code-base-investigator} & 178 \\
        \texttt{iris-hep/func\_adl} & 185 \\
        \texttt{juaAI/stationbench} & 41 \\
        \texttt{kaste/mockito-python} & 93 \\
        \texttt{lmfit/lmfit-py} & 989 \\
        \texttt{mesonbuild/meson} & 14291 \\
        \texttt{mmcdermott/MEDS\_transforms} & 242 \\
        \texttt{networkx/networkx} & 7804 \\
        \texttt{omni-us/jsonargparse} & 707, 711 \\
        \texttt{owkin/PyDESeq2} & 356 \\
        \texttt{package-url/packageurl-python} & 178 \\
        \texttt{pgmpy/pgmpy} & 1905, 1906 \\
        \texttt{rayokota/jsonata-python} & 14 \\
        \texttt{reframe-hpc/reframe} & 3449 \\
        \texttt{scitokens/scitokens} & 202 \\
        \texttt{smarr/ReBench} & 278 \\
        \texttt{sphinx-doc/sphinx} & 13261, 13382 \\
        \texttt{sympy/sympy} & 27462, 27489, 27510, 27512, 27524, 27559, 27593, 27708, 27741, 27809 \\
        \texttt{tianocore/edk2-pytool-library} & 698 \\
        \texttt{tobymao/sqlglot} & 4563, 4569, 4618, 4643, 4661, 4683, 4696, 4935, 4987, 5015 \\
        \texttt{twisted/towncrier} & 687 \\
        \texttt{ua-parser/uap-python} & 255 \\
        \texttt{zarr-developers/zarr-python} & 2629, 2661, 2679, 2758, 2996 \\
        \bottomrule
    \end{tabular}
    \caption{Complete SWE-rebench evaluation subset: 77 Python tasks from
    47 repositories. Each original instance ID has the form
    \texttt{owner\_\_repository-number}; combine the repository in the left
    column with each numeric suffix in the right column to recover it.}
    \label{tab:rebench-task-sources}
\end{table*}

\subsection{Qoder Scaffold and Tools}
\label{app:qoder-scaffold}

Our agents use the Qoder scaffold~\citep{qoder2026tools} to interact with
task repositories. The policy issues structured tool calls, and the
scaffold executes them and appends the returned observations to the
interaction history before the next policy decision.
Table~\ref{tab:qoder-tools} summarizes the available tools for repository
navigation, file editing, terminal execution, diagnostics, and task
planning.

\paragraph{Agent input construction.}
Each rollout begins with a scaffold system message and a task-specific user
message. The system message specifies repository exploration, code editing,
tool-use discipline, and verification behavior. The user message combines the
issue description with the workspace location and repository context. To vary
surface wording without changing the task, the issue description is inserted
into one of 28 semantically equivalent instruction wrappers sampled at
runtime. Tool schemas are supplied separately from the prompt text. The
following abridged template shows the task-dependent fields; it is a
presentation of the input structure rather than the complete runtime prompt:
\begin{quote}
\small\raggedright\ttfamily
\textless user\_query\textgreater\par
\{issue wrapper containing the task-specific issue\}\par
\textless /user\_query\textgreater

\medskip
\textless project\_instructions\textgreater\par
Workspace: \{workspace\_path\}\par
Repository context: \{catalog\}\par
\textless /project\_instructions\textgreater
\end{quote}

We disable dedicated web-search and web-fetch tools during both training
and evaluation. Benchmark evaluation additionally blocks terminal-based
retrieval of external source code, patches, or existing solutions,
including remote-repository downloads and installation of another version
of the target project. Installation of missing third-party dependencies
is permitted.

\begin{table*}[!tbp]
    \centering
    \small
    \setlength{\tabcolsep}{5pt}
    \renewcommand{\arraystretch}{1.08}
    \begin{tabular}{@{}p{0.25\textwidth}p{0.71\textwidth}@{}}
        \toprule
        Tool & Function \\
        \midrule
        \texttt{SearchCodebase} & Locate relevant code through semantic search. \\
        \texttt{SearchFile} & Find workspace files matching a path or glob pattern. \\
        \texttt{Grep} & Search file contents for text or regular-expression matches. \\
        \texttt{ListDir} & Inspect directory contents and repository structure. \\
        \texttt{Read} & Read files from the task workspace. \\
        \texttt{Write} & Create files or replace their contents. \\
        \texttt{SearchReplace} & Apply targeted text replacements to existing files. \\
        \texttt{DeleteFile} & Remove files from the workspace. \\
        \texttt{Bash} & Execute shell commands, including builds and local tests. \\
        \texttt{GetTerminalOutput} & Retrieve output from a previously started terminal command. \\
        \texttt{GetProblems} & Inspect compiler and linter diagnostics for a code file. \\
        \texttt{LSP} & Query symbol definitions, references, implementations, and call hierarchies. \\
        \texttt{CreatePlan} & Create or update a plan for completing the task. \\
        \texttt{TodoWrite} & Maintain a task list and track progress. \\
        \texttt{EnvInitCheck} & Check workspace initialization and code-index readiness. \\
        \texttt{FetchRules} & Read the contents of named rules supplied by the scaffold. \\
        \bottomrule
    \end{tabular}
    \caption{Tools exposed by our Qoder scaffold. Dedicated web-search and
    web-fetch tools are disabled and excluded from the tool set.}
    \label{tab:qoder-tools}
\end{table*}

\subsection{Comparison Protocol}
\label{app:baseline-configuration}

All 9B methods start from the same Qwen3.5-9B checkpoint and use the same
2,958-task training corpus. The main comparison uses a 64k working context
with compaction during both training and evaluation. Across methods, we keep
the evaluation task lists, Qoder scaffold, tool restrictions, and benchmark
evaluators fixed. Task success is determined by the benchmark evaluator on
the submitted repository patch; neither the agent's final response nor its
training reward determines correctness.

CompactionRL (PPO) uses a learned critic, cross-trajectory generalized
advantage estimation, and correctness reward $R=C$. GRPO also uses $R=C$,
without branching or efficiency credit. As in Table~\ref{tab:credit-ablation},
the termination-reward variant changes the reward to $R=0.9C+0.1F$.
The full-trajectory efficiency variant retains this reward and additionally
applies an action-based efficiency adjustment to all trainable tokens of
successful complete rollouts, without branching. Hinge uses
$R=0.9C+0.1F$ together with boundary-based comparisons, the correctness gate,
suffix-level efficiency credit, and hierarchical loss weighting described in
Section~\ref{sec:methodology}. These configurations share the evaluation
protocol while changing the training objective under comparison.

Hardware allocations for both model scales are summarized in
Appendix~\ref{app:training-configuration}.

% Queue this plot before its discussion so it can share the page with the text.
\begin{figure}[!t]
    \centering
    \includegraphics[width=\columnwidth]{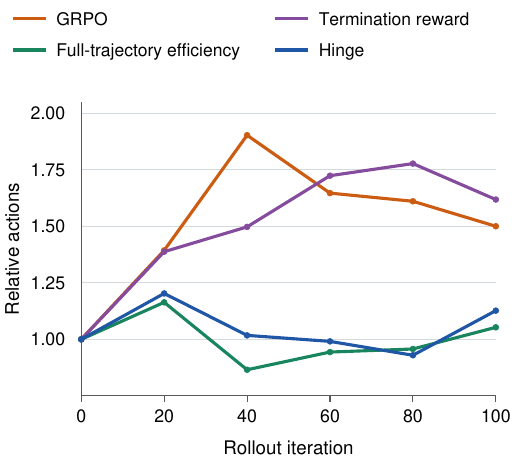}
    \caption{Action-growth ablations from Table~\ref{tab:credit-ablation}
    (64k compaction; initial = 1). \emph{Termination reward} adds
    normal-termination feedback to GRPO. \emph{Full-trajectory efficiency}
    retains that reward and adds efficiency credit to all trainable tokens
    of successful rollouts, without branching. Hinge uses boundary-based
    comparisons and suffix credit.}
    \label{fig:action-reward-ablation}
\end{figure}

% Queue the following cost tables one column early; their discussion follows below.
\begin{table*}[!tbp]
    \centering
    \small
    \setlength{\tabcolsep}{4pt}
    \begin{tabular}{@{}llcrrrrrr@{}}
        \toprule
        & & & \multicolumn{2}{c}{ReBench} & \multicolumn{2}{c}{Verified} & \multicolumn{2}{c}{Multilingual} \\
        \cmidrule(lr){4-5}\cmidrule(lr){6-7}\cmidrule(lr){8-9}
        Method & Window & Compaction & Actions & Tokens (k) & Actions & Tokens (k) & Actions & Tokens (k) \\
        \midrule
        CompactionRL (PPO) & 64k & Yes & 44.6 & 11.1 & 66.6 & 15.2 & 71.9 & 17.6 \\
        GRPO & 64k & Yes & 78.2 & 18.8 & 119.2 & 25.9 & 96.4 & 21.5 \\
        Hinge & 64k & Yes & 45.6 & 14.9 & 75.6 & 20.3 & 73.0 & 21.3 \\
        \midrule
        GRPO & 64k & No & 53.1 & 13.9 & 67.9 & 17.3 & 73.7 & 17.4 \\
        GRPO & 128k & No & 77.6 & 20.4 & 105.7 & 25.2 & 111.6 & 26.8 \\
        GRPO & 256k & No & 76.8 & 28.8 & 93.1 & 31.4 & 94.2 & 31.4 \\
        \bottomrule
    \end{tabular}
    \caption{Mean execution costs over successful trajectories. Generated
    tokens include summaries; actions exclude summary calls. Token counts are
    in thousands. Rows contain different successful-task populations.}
    \label{tab:successful-costs}
\end{table*}

\begin{table*}[!tbp]
    \centering
    \small
    \setlength{\tabcolsep}{6pt}
    \begin{tabular}{@{}llrrrrr@{}}
        \toprule
        & & & \multicolumn{2}{c}{Mean actions} & \multicolumn{2}{c}{Change (\%)} \\
        \cmidrule(lr){4-5}\cmidrule(lr){6-7}
        Baseline & Benchmark & $n$ & Baseline & Hinge & Actions & Tokens \\
        \midrule
        GRPO & ReBench & 32 & 79.57 & 48.47 & $-39.1$ & $-16.0$ \\
        GRPO & Verified & 229 & 117.17 & 73.82 & $-37.0$ & $-21.7$ \\
        GRPO & Multilingual & 89 & 96.51 & 66.90 & $-30.7$ & $-7.6$ \\
        \midrule
        CompactionRL (PPO) & ReBench & 29 & 50.78 & 45.79 & $-9.8$ & $+20.9$ \\
        CompactionRL (PPO) & Verified & 220 & 64.46 & 72.07 & $+11.8$ & $+31.3$ \\
        CompactionRL (PPO) & Multilingual & 88 & 71.22 & 67.81 & $-4.8$ & $+12.2$ \\
        \bottomrule
    \end{tabular}
    \caption{Costs on tasks solved by both the baseline and Hinge; $n$ is the
    number of shared successful tasks. Successful repeats are averaged within
    tasks before averaging across the shared set. Changes are relative to the
    baseline; negative values indicate lower cost for Hinge.}
    \label{tab:cross-method-costs}
\end{table*}

\subsection{Action Dynamics under Reward and Credit Ablations}
\label{app:action-reward-ablation}

Figure~\ref{fig:action-reward-ablation} compares the execution lengths of the
configurations in Table~\ref{tab:credit-ablation}. All use a 64k working
context with compaction. The legend label \emph{Termination reward} denotes
the table's GRPO variant with $R=0.9C+0.1F$. \emph{Full-trajectory efficiency}
denotes the next cumulative variant: it keeps this reward, compares total
action counts among successful complete rollouts for the same task, and
assigns each rollout's efficiency adjustment to all of its trainable tokens.
Neither variant branches at compaction boundaries. Hinge uses the same reward
with boundary-based comparisons and suffix-level efficiency credit.
Each curve averages evaluation actions over the
three benchmarks and normalizes this mean by the same run's initial value.

Termination reward alone does not prevent action growth. At iteration 80,
its normalized action count reaches 1.78, whereas adding full-trajectory
efficiency keeps it at 0.96; Hinge is at 0.93. The full-trajectory variant
remains close to or below its initial action count from iteration 40 onward,
showing that efficiency feedback can curb execution growth. This effect does
not by itself ensure stronger task performance: full-trajectory efficiency
reduces SWE-rebench success from 35.71\% to 30.84\% relative to termination
reward alone, although it improves Verified and Multilingual.
Hinge achieves higher success rates on all three benchmarks while also
controlling action growth. These results support evaluating efficiency
credit jointly with task success and favor Hinge's combined boundary-based
comparison and suffix-credit design over the full-trajectory configuration.

\subsection{Trajectory Cost Measurement}
\label{app:trajectory-analysis}

We measure execution cost using environment actions and generated tokens.
Environment actions count policy-generated interaction turns, including the
final response, but exclude summary-generation calls. Generated tokens include
execution and summary outputs while excluding prompts and tool observations.

Table~\ref{tab:successful-costs} conditions each row on that method's
successful trajectories; because the solved-task populations differ, its
absolute values should not be compared across rows. Table~\ref{tab:cross-method-costs}
instead restricts each method pair to tasks solved by both methods. Successful
repeats are averaged within each task before averaging over the shared task
set, controlling the task composition of the cost comparison.

\end{document}